\ifdefined\pdfminorversion\pdfminorversion=7\relax\fi
\PassOptionsToClass{balance=false}{kddarxiv}
\documentclass[sigconf]{kddarxiv}

\graphicspath{{Figs/}}
\AtBeginDocument{%
}

\copyrightyear{2027}
\acmYear{2027}
\setcopyright{cc}
\setcctype{by}
\acmConference[KDD '27]{Proceedings of the 33rd ACM SIGKDD Conference on Knowledge Discovery and Data Mining V.1}{August 01--05, 2027}{San Jose, CA, USA}
\acmBooktitle{Proceedings of the 33rd ACM SIGKDD Conference on Knowledge Discovery and Data Mining V.1 (KDD '27), August 01--05, 2027, San Jose, CA, USA}
\acmDOI{10.1145/3862868.3871685}
\acmISBN{979-8-4007-3134-1/2027/08}
\title[Extract Broadly, Calibrate Locally]{Extract Broadly, Calibrate Locally: Formulation-aware Multi-Fidelity Learning for Flame-Retardant Polymers}
\author{Neyan Zhao}
\authornote{These authors contributed equally to this work.}
\affiliation{%
 \department{State Key Laboratory of Fire Science}
 \institution{University of Science and Technology of China}
 \city{Hefei}
 \state{Anhui}
 \country{China}}
\email{zny315@mail.ustc.edu.cn}

\author{Dichang Zhang}
\authornotemark[2]
\affiliation{%
  \department{Department of Computer Science}
  \institution{Stony Brook University}
  \city{Stony Brook}
  \state{New York}
  \country{USA}}
\email{diczhang@cs.stonybrook.edu}

\author{Jiaqi Deng}
\authornotemark[2]
\affiliation{%
  \department{School of Computer Science}
  \institution{University of Technology Sydney}
  \city{Sydney}
  \state{New South Wales}
  \country{Australia}}
\email{jiaqi.deng@student.uts.edu.au}

\author{Bibo Wang}
\affiliation{%
 \department{State Key Laboratory of Fire Science}
 \institution{University of Science and Technology of China}
 \city{Hefei}
 \state{Anhui}
 \country{China}}
\email{wbibo@ustc.edu.cn}

\author{Yixin Hu}
\correspondingauthor
\affiliation{%
 \department{State Key Laboratory of Fire Science}
 \institution{University of Science and Technology of China}
 \city{Hefei}
 \state{Anhui}
 \country{China}}
\authornote{Also with Suzhou Key Laboratory for Urban Public Safety, Suzhou Institute for Advanced Research, University of Science and Technology of China, Suzhou, Jiangsu, 215123, PR China.}
\email{yixinhu@ustc.edu.cn}

\renewcommand{\shortauthors}{Neyan Zhao, Dichang Zhang, Jiaqi Deng, Bibo Wang, \& Yixin Hu}



\begin{document}
\begin{abstract}
Recent advances in language-model-based information extraction have enabled the construction of large-scale structured datasets from scientific literature. However, existing efforts primarily focus on recovering published records. When the resulting datasets are used directly for downstream modeling, measurements from different studies are effectively treated as comparable. For flame-retardant polymers, this assumption rarely holds because measured fire performance depends strongly on laboratory-specific experimental conditions, and literature data therefore require calibration before they can support reliable prediction in a target laboratory.
We address this challenge by introducing a reusable flame-retardant literature database together with a laboratory-specific calibration framework. We formulate the setting as literature-to-laboratory multi-fidelity learning, in which heterogeneous literature records provide broad supervision, while a limited number of controlled laboratory measurements define the target experimental domain. To implement this framework, a staged language-model pipeline is developed that reconstructs complete formulation-level records from full-text scientific papers. Guided by a flame-retardant-specific schema, the pipeline identifies the materials comprising each tested formulation and links them to the corresponding fire-performance measurements. The pipeline extracts 5,417 consolidated formulation records from 535 papers on ethylene–vinyl acetate (EVA) and related polyolefin composites. 
Preliminary experiments show that models trained directly on the literature achieve competitive zero-shot performance in categorical fire-performance prediction but generalize poorly to quantitative laboratory measurements. To bridge this gap, we combine commensurability-weighted pooling and constrained positive-affine transfer using a Bayesian posterior weight. 38 EVA formulations are prepared under controlled experimental conditions for transfer evaluation. Experiments show that our method achieves lower mean RMSE than both standalone backbones in five of the six endpoint--budget comparisons. The literature and laboratory datasets, extraction pipeline, and calibration code are publicly available at \url{https://github.com/zny315/ny_MLmaterials}.
\end{abstract}

\maketitle
\begin{figure*}[t]
    \centering
    \includegraphics[width=\textwidth]{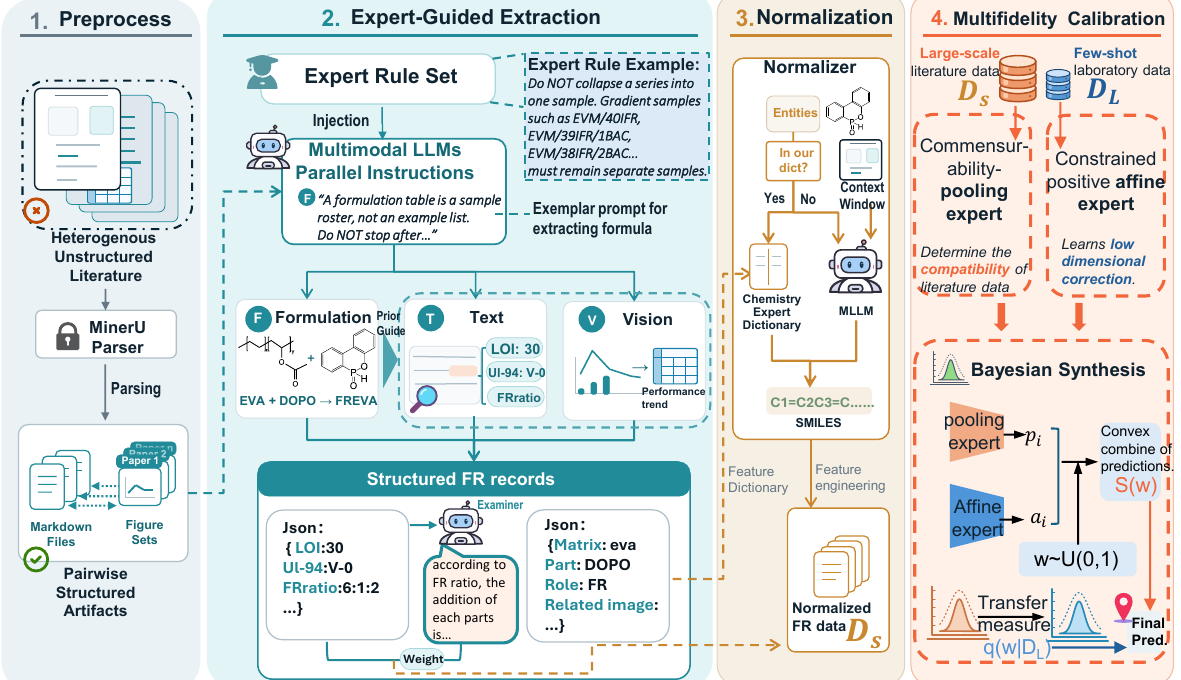}
    \caption{Overview of the proposed Literature-to-Laboratory Multi-fidelity Learning framework. Scientific papers are parsed first, then processed through expert-guided multimodal extraction to reconstruct formulation-centered flame-retardant records, and normalized into a model-ready literature dataset $\mathcal{D}_S$. Bayesian multi-fidelity calibration then combines a literature pooling expert with a constrained affine expert learned from few-shot laboratory data $\mathcal{D}_L$ to produce laboratory-conditioned predictions.}
    \Description{A flow diagram connects literature parsing, formulation and performance extraction, and normalization to Bayesian calibration with laboratory measurements.}
    \label{fig:teaser}
\end{figure*}
\section{Introduction}

Materials discovery underpins advances in energy, electronics, transportation, and infrastructure~\cite{li2024asymmetric,zhang2022single}, yet developing new materials remains a costly and time-consuming process that often requires extensive experimental trials~\cite{butler2018machine}. Data-driven predictive modeling offers a promising paradigm by screening candidate formulations before fabrication and testing~\cite{abu2026artificial,liu2022advanced}. The success of such models depends critically on the availability of large-scale data linking material formulations to measured properties. Scientific literature represents one of the largest repositories of materials knowledge with experiment evidence describing formulations, processing conditions, and measured properties across material systems~\cite{audus2017polymer,chen2021polymer,Tshitoyan2019MaterialsEmbeddings,Olivetti2020NLPMaterials}. Recent advances in multimodal large language models (MLLMs)~\cite{wang2024qwen2,liu2023visual} have substantially improved document understanding and enabled the automatic extraction of structured knowledge from unstructured scientific literature~\cite{wang2024docllm,fan2024openchemie,dagdelen2024structured}. Consequently, literature-derived datasets are increasingly being used to support materials-property prediction~\cite{court2021inverse,huang2026text}. Flame-retardant polymers represent an important yet underexplored application of this emerging paradigm. These materials play a critical role in protecting human life and property~\cite{laoutid2009new,lazar2020flame,ZHAO2026174053}, and initial studies have demonstrated the potential of data-driven modeling for predicting their properties~\cite{zhang2022accelerated,phan2025machine}. However, existing efforts rely on relatively small, manually curated datasets and do not systematically leverage the abundant experimental evidence reported across the scientific literature. Unlocking this largely untapped source of supervision requires overcoming two fundamental challenges: formulation representation and literature-to-laboratory adaptation.
\paragraph{Formulation representation.}
The performance of flame-retardant polymers depends not only on the constituent materials and their loadings, but also on the functional and structural relationships among components~\cite{morgan2013overview,sut2015interactions}. For example, a core--shell flame retardant is an engineered hierarchical structure rather than a simple combination of two independently added substances~\cite{feng2017fire}. Formulations with similar nominal compositions may therefore exhibit substantially different behaviors because of differences in their internal organization, as illustrated in Fig.~\ref{wrong_retreival}. Existing materials information extraction pipelines~\cite{swain2016chemdataextractor,yi2025matablegpt,shetty2023general,mavracic2021chemdataextractor} typically extract isolated facts without reconstructing formulation-level representations that preserve these relationships. Moreover, the information defining a complete formulation is often distributed across multiple sections, tables, and figures of a paper. Its recovery therefore requires document-level aggregation and reconciliation of evidence rather than the local and independent extraction of individual observations.

\paragraph{Literature-to-laboratory adaptation.}
Even when formulations are correctly reconstructed, measurements reported across heterogeneous studies are not directly comparable. Material performance depends not only on formulation composition, but also on environmental conditions, specimen preparation, testing protocols, and laboratory-specific practices~\cite{oztekin2012sources,schartel2007development}. Consequently, nominally identical formulations may exhibit substantially different measured properties across laboratories and experimental settings. This issue is particularly pronounced for flame-retardant polymers, for which metrics such as peak heat release rate (pHRR) and total heat release (THR) are highly sensitive to testing conditions and protocols. Literature measurements should therefore be treated as heterogeneous scientific evidence rather than interchangeable ground-truth labels. Existing fire-performance prediction studies, however, commonly train directly on pooled literature measurements~\cite{li2025practical,chen2023machine}, implicitly treating them as equivalent supervision signals and overlooking their study-specific heterogeneity.

To address the first challenge, we develop a formulation-centered, MLLM-based pipeline that reconstructs complete formulation structures from long, multimodal scientific documents. At its core is an expert-designed schema that encodes domain knowledge specific to flame-retardant polymers, including formulation components, additive functions, component loadings, and entity--part relationships. Because the information defining a formulation is often distributed across text, tables, and figures, the pipeline decomposes the task into document preprocessing, expert-guided extraction, and data normalization. It then aggregates the extracted evidence into consolidated formulation-level records, preserving both consistency across the document and the physical relationships among internal components. Applied to 535 papers on EVA-, PE-, and POE-based flame-retardant polymers, the pipeline produces 5,417 consolidated formulations represented by 28,623 linked formulation--entity, entity--part, and performance records.

To address the second challenge, we introduce a literature-to-laboratory multi-fidelity calibration framework. The framework builds on the complementary strengths of controlled laboratory experiments and scientific literature: laboratory experiments provide reliable but limited observations (\textit{high fidelity, low coverage})~\cite{chen2021learning}, whereas the literature broadly covers the formulation space but contains substantial structural and measurement heterogeneity (\textit{low fidelity, high coverage})~\cite{cheung2024polyie}. The framework uses a small number of measurements collected under a consistent target-laboratory protocol to calibrate the broad but heterogeneous evidence learned from the literature. It comprises two complementary experts: a commensurability-weighted pooling expert that determines how strongly literature and laboratory observations should be pooled, and a positive-affine expert that estimates systematic differences in scale and offset between literature-based predictions and target-laboratory measurements. A Bayesian synthesis step then combines their predictions according to their support from the available laboratory data. In this way, the proposed framework transforms literature mining from passive data collection into a laboratory-guided learning process capable of supporting practical experimental decision-making.

\begin{figure}
    \centering
    \includegraphics[width=\linewidth]{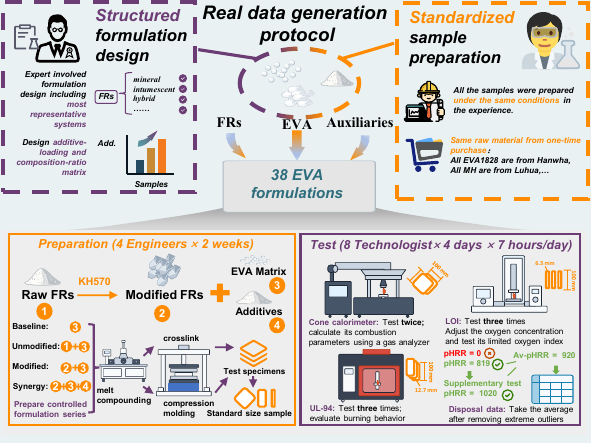}
    \caption{Laboratory data generation protocol for 38 EVA formulations. Expert-guided structured formulation design is followed by standardized preparation, including flame-retardant modification, melt compounding, compression molding, and specimen cutting. Four engineers complete sample preparation over two weeks, after which eight technologists conduct repeated cone-calorimetry, LOI, and UL-94 vertical burning tests over four days under consistent experimental conditions. The cone panel illustrates a supplementary run. Reported cone-calorimetry values are means over valid replicate runs.}
    \Description{The laboratory workflow covers 38 EVA formulations, including one neat-EVA control, from formulation design and specimen preparation to three fire-performance tests.}
    \label{fig:protocol}
\end{figure}

To provide the controlled, laboratory-specific observations required for calibration, we prepare and test 38 ethylene--vinyl acetate (EVA) formulations (37 candidate flame-retardant composites and one neat-EVA control) under the standardized protocol shown in Fig.~\ref{fig:protocol}. The protocol covers expert-guided formulation design, flame-retardant modification, melt compounding, compression molding, specimen preparation, and repeated cone-calorimetry, limiting oxygen index (LOI), and UL-94 vertical-burning tests. By holding material sourcing, sample preparation, and testing conditions consistent across formulations, these experiments define the target laboratory domain against which literature-derived predictions are evaluated and calibrated.

We first assess the zero-shot transferability of the extracted literature data on three practically important fire-performance quantities: LOI and pHRR as regression tasks, and UL-94 rating as a classification task. Models trained exclusively on the extracted literature data achieve competitive performance on UL-94 classification, providing evidence that the proposed extraction pipeline recovers useful formulation-property relationships. However, their zero-shot performance deteriorates substantially on LOI and pHRR regression, for which accurate numerical alignment with the target laboratory is required. This contrast indicates that literature data can capture coarse performance trends but cannot, on its own, provide sufficiently precise laboratory-specific predictions. Applying our multi-fidelity calibration framework consistently and substantially improves regression performance across different laboratory-data budgets, demonstrating that a small number of controlled experiments can effectively adapt broad but heterogeneous literature evidence to a target laboratory.

Our contributions are: (1) a formulation-centered MLLM pipeline that reconstructs complete flame-retardant polymer formulations from long, multimodal scientific documents. Through an expert-designed schema and document-level evidence aggregation, the pipeline preserves component functions, loadings, and structural relationships that are typically lost by fact-level extraction methods. (2) Frame the use of heterogeneous literature measurements as a literature-to-laboratory multi-fidelity learning problem and introduce a Bayesian calibration framework that combines commensurability-weighted pooling with positive-affine adaptation. (3) A directly usable package comprising the consolidated literature dataset, measurements from 38 controlled laboratory formulations, and the complete implementation for literature extraction, data processing, predictive modeling, and multi-fidelity calibration. These resources support both immediate flame-retardant property prediction and the development and evaluation of future extraction and literature-to-laboratory adaptation methods.


\section{Related Works}

\subsection{Materials Informatics}

\textbf{Materials information extraction} has progressed from text-focused pipelines to schema-guided and document-level systems. ~\cite{dagdelen2024structured} demonstrated that large language models can populate predefined scientific schemas from text, while Shetty et al. developed an NLP pipeline for extracting polymer--property records at scale~\cite{shetty2023general}. DiSCoMaT combines composition tables with captions and surrounding text to recover materials, constituents, and amounts~\cite{gupta2023discomat}. POLYIE processes full-length polymer papers using named-entity recognition and variable-length N-array relation extraction to connect materials with properties~\cite{cheung2024polyie}. These systems provide stable foundations for polymer literature data extraction. However, flame-retardant modeling not only requires the tested formulation, but its internal relationships within the materials and the testing conditions to serve as the learning unit as well. 

\textbf{Data-Driven Flame-Retardant Polymer Modeling} Literature-derived datasets have supported several flame-retardant polymer prediction tasks. Chen et al. predicted LOI from molecular descriptors and additive loading~\cite{chen2023machine}. Xiao et al. trained models for cone data using 219 metal-hydroxide composite records and evaluated them on five separately prepared formulations~\cite{xiao2023flame}. Li et al. modeled LOI, pHRR, and UL-94 while splitting data by molecular group to reduce structural leakage~\cite{li2025practical}. These studies establish useful formulation features, prediction targets, and evaluation practices from non-homogeneous sources, either literature data or laboratory data. However, no strategies explicitly estimate how predictions learned from heterogeneous literature measurements should be adapted to a target-laboratory condition.

\subsection{Cross-Laboratory Calibration and Multi-Fidelity Learning}

Classical Bayesian multi-fidelity models couple low- and high-fidelity responses through a probabilistic dependence structure. Kennedy and O'Hagan used correlated Gaussian processes to combine inexpensive approximate simulations with a smaller number of expensive high-fidelity runs~\cite{chen2021learning,kennedy2000predicting}. Their Bayesian calibration frameworks further separate observation error, uncertain calibration parameters, and discrepancy between a model and the physical system~\cite{kennedy2001calibration}. A second relevant line of work concerns adaptive borrowing from historical or external data. Power priors temper the historical-data likelihood to control its influence on current inference~\cite{ibrahim2000power}, while commensurate-prior models learn stronger borrowing when historical and current parameters agree and weaken it when they conflict~\cite{hobbs2011hierarchical}. Our pooling expert follows this conflict-aware principle, but implements it in predictive-residual space.

 Bayesian model averaging propagates uncertainty over a discrete set of candidate models through posterior model probabilities~\cite{hoeting1999bayesian}, whereas predictive stacking learns combination weights from leave-one-out predictive performance~\cite{yao2018stacking}. Our approach does not assume that either transfer expert is the true model. Instead, it forms strict leave-one-out predictions from two specialists designed for different failure modes-data-level pooling and prediction-level affine correction-and places a posterior over their convex mixing weight. Integrating this weight rather than selecting an expert or tuning a point weight is particularly useful when only a few target-laboratory observations are available.

\section{Literature and Laboratory Data Construction}
\label{sec:data_construction}

\subsection{Task Definition and Extraction Workflow}

We define the extraction target as a complete formulation record including FR relevant inner material relationships. Given a scientific paper, the pipeline produces three linked views: formulation entities, internal parts of modified entities, and sample-level performance measurements. Each entity represents a material actually added to the polymer formulation, whereas precursors or treatment agents used to prepare a modified additive are represented as parts of that final entity with its inner relationship to other parts, such as base of the surface-treatment relationship or core of the core-shell relationship.

As illustrated in Figure~\ref{fig:teaser}, each paper is first converted by MinerU~\cite{wang2024mineru} into Markdown text, and image artifacts. The extraction then proceeds through three stages. First, a multimodal formulation stage constructs a paper-wide sample roster and extracts the entities and entity-part relations associated with each sample. It also records figure locators, identifying the specific image regions required for subsequent targeted visual structure extraction. The resulting formulation roster then conditions two parallel downstream branches. A text- and table-focused performance branch uses the roster only as an alignment anchor and links reported measurements to the corresponding samples. In parallel, a supplemental visual-performance branch uses the same roster for sample alignment and recover values for which the metric, sample identity, and visual evidence can be reliably identified. Finally, a text-first merge retains explicit text or table values when available and uses visual values only to fill missing fields. The resulting linked hierarchical tables are passed to the normalization stage.

\subsection{Literature Dataset for Flame-Retardant Modeling}

Applying the proposed workflow to 535 full-text papers covering EVA and related polyolefin systems, we construct a literature dataset of 5,417 reconstructed flame-retardant formulations. The dataset schema is designed from the information requirements of downstream flame-retardant modeling. In particular, it retains the relations among the parts of a formulation, together with their functional roles, loadings, performance measurements, testing conditions, and evidence provenance. Beyond its scale, the dataset therefore contributes a task-oriented representation of the chemical and structural distinctions required to model flame-retardant systems. The linked hierarchical tables support auditing, formulation retrieval, and alternative downstream representations, while the wide table is retained only as a derived convenience view for manual inspection, not for modeling.

\subsection{Controlled Laboratory Dataset}

In parallel with the literature benchmark, we construct a controlled target-domain dataset consisting of 37 mineral-based flame-retardant EVA formulations and one reference control formulation (T01). The formulations were designed to cover different mineral flame retardants systems. This structured design provides controlled comparisons among formulations while covering the principal variables considered in the target material system.

All 38 formulations were prepared and tested using the same in-laboratory protocol, as shown in Fig~\ref{fig:protocol}. Repeated measurements were used to characterize testing variability under the protocol. The complete formulation matrix, measurement results, and experimental procedures are provided in Appendices~\ref{sec:inlab_protocol} and~\ref{sec:inlab_results}.

The two datasets serve complementary purposes. The literature dataset contains a large amount of heterogeneous data whereas the controlled 38 formulation dataset defines the target laboratory domain used in the subsequent calibration experiments. This separation allows extraction quality and literature-to-laboratory transfer to be evaluated as distinct components of the overall framework.

\subsection{Extraction Benchmark Results}

\begin{figure}[!t]
\centering
\includegraphics[width=\columnwidth]{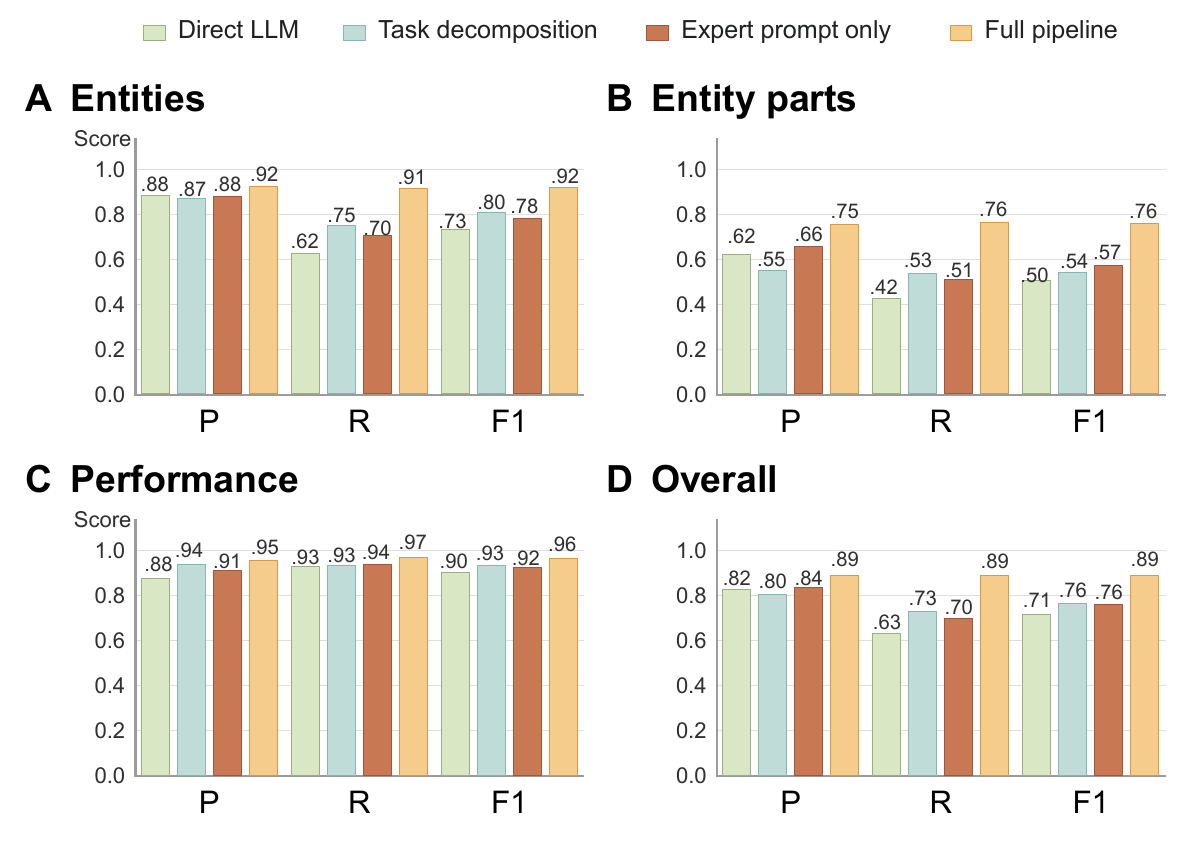}
\caption{Full-paper extraction on GT50 under hierarchical, order-invariant matching. The panels report micro-averaged precision (P), recall (R), and F1 for formulation entities, entity parts, performance records, and all 31 scored fields.}
\Description{Four grouped bar charts compare Direct LLM, Task Decomposition Only, Expert Prompt Only, and the Full Pipeline on entity, entity-part, performance, and overall extraction.}
\label{fig:extraction-ablation}
\end{figure}

\textbf{Reconstructing complete formulations from scientific literature remains challenging for current foundation MLLMs.} We evaluate the workflow on a manually inspected benchmark (GT50) to quantify the contribution of each component. Implementation details are provided in Appendix~\ref{sec:supp_gt50}. As shown in Fig.~\ref{fig:extraction-ablation}, the Full Pipeline achieves the best overall performance, improving F1 by 0.174, 0.127, and 0.124 over Direct LLM, Expert Prompt Only, and Task Decomposition Only, respectively. Notably, the relatively poor performance of Direct LLM indicates that reconstructing complete formulations from scientific articles remains challenging for current foundation MLLMs when approached as a single-pass extraction task. The gains achieved by the Full Pipeline demonstrate that detailed expert instructions and task decomposition are complementary, with both playing a critical role in recovering formulation entities and their additive structures. Among all views, entity-part extraction remains the most challenging, suggesting that modeling fine-grained additive relationships is still the primary bottleneck. The instruction variants are described in Appendix~\ref{sec:prompt_ablation}.

\textbf{Zero-shot Literature-to-lab Transfer.} We also compare literature-only models with lab-only models trained on $N\in\{2,5,10\}$ formulations using ridge/logistic regression~\cite{hoerl2000ridge,cox1958regression}, Gaussian processes~\cite{rasmussen2003gaussian}, HistGradientBoosting~\cite{friedman2001greedy}, random forests~\cite{breiman2001random}, and TabPFN~\cite{hollmann2025accurate}. All results are reported over 32 trials. As shown in Table~\ref{tab:ul94-benchmark}, literature-trained TabPFN achieves $.950$ AUC on UL-94, outperforming the best lab-only result of $.795$ at $N=10$, demonstrating that the extracted data capture transferable categorical relationships. For regression (Table~\ref{tab:single-domain-benchmark}), literature-only models capture useful trends but remain below the best $N=10$ lab-only models: $R^2$ is $.245$ versus $.413$ for LOI and $.338$ versus $.619$ for pHRR. Meanwhile, lab-only learning is unreliable at small $N$. These complementary limitations motivate calibrating broad literature supervision with limited target-laboratory measurements.

\begin{table*}[t]
\centering
\caption{Lab-only and literature-only regression benchmarks for LOI and pHRR over 32 trials. Each entry reports RMSE$\downarrow$ / $R^2\uparrow$ as mean $\pm$ sample SD across trials. Lab-only results are grouped by the number $N$ of held-in laboratory formulations, whereas literature-only models use no laboratory data for training and are therefore independent of $N$. Bold marks the best mean within each endpoint, training domain, and laboratory budget.}
\label{tab:single-domain-benchmark}
\scriptsize
\setlength{\tabcolsep}{3.5pt}
\begin{tabular}{@{}llcccc@{}}
\toprule
& & \multicolumn{3}{c}{Lab} & Literature \\
\cmidrule(lr){3-5}\cmidrule(lr){6-6}
Endpoint & Model & $N=2$ & $N=5$ & $N=10$ & $N$-independent \\
\midrule
LOI & Training mean & $.247\pm.041/-.434\pm.554$ & $.229\pm.020/-.190\pm.225$ & $.220\pm.016/-.136\pm.182$ & $.216\pm.007/-.066\pm.039$ \\
& Ridge~\cite{hoerl2000ridge} & $.346\pm.245/-2.954\pm8.681$ & $.347\pm.290/-3.765\pm10.024$ & $.202\pm.101/-.150\pm1.573$ & $.383\pm.012/-2.364\pm.367$ \\
& Gaussian process~\cite{rasmussen2003gaussian} & $\mathbf{.245\pm.042/-.412\pm.558}$ & $.218\pm.025/-.087\pm.246$ & $.200\pm.027/.062\pm.245$ & $\mathbf{.182\pm.008/.245\pm.070}$ \\
& HistGradientBoosting~\cite{friedman2001greedy} & $.247\pm.041/-.434\pm.554$ & $.229\pm.020/-.190\pm.225$ & $.175\pm.037/.262\pm.311$ & $.277\pm.010/-.765\pm.193$ \\
& Random forest~\cite{breiman2001random} & $.247\pm.045/-.432\pm.588$ & $\mathbf{.206\pm.036/.021\pm.326}$ & $.161\pm.028/.378\pm.239$ & $.367\pm.010/-2.082\pm.342$ \\
& TabPFN~\cite{hollmann2025accurate} & $.251\pm.041/-.476\pm.571$ & $.207\pm.066/-.068\pm.930$ & $\mathbf{.155\pm.039/.413\pm.330}$ & $.218\pm.009/-.085\pm.105$ \\
\midrule
pHRR & Training mean & $.204\pm.025/-.490\pm.562$ & $.188\pm.014/-.250\pm.314$ & $.177\pm.014/-.161\pm.270$ & $.254\pm.004/-1.311\pm.440$ \\
& Ridge~\cite{hoerl2000ridge} & $.202\pm.065/-.581\pm1.175$ & $.154\pm.055/.081\pm.609$ & $\mathbf{.096\pm.031/.619\pm.296}$ & $.208\pm.010/-.542\pm.267$ \\
& Gaussian process~\cite{rasmussen2003gaussian} & $.202\pm.022/-.455\pm.504$ & $.168\pm.035/-.016\pm.388$ & $.109\pm.041/.540\pm.284$ & $.162\pm.009/.064\pm.119$ \\
& HistGradientBoosting~\cite{friedman2001greedy} & $.204\pm.025/-.490\pm.562$ & $.188\pm.014/-.250\pm.314$ & $.131\pm.035/.358\pm.278$ & $.151\pm.013/.198\pm.043$ \\
& Random forest~\cite{breiman2001random} & $\mathbf{.198\pm.027/-.414\pm.572}$ & $.157\pm.040/.125\pm.345$ & $.104\pm.034/.599\pm.225$ & $\mathbf{.138\pm.013/.338\pm.023}$ \\
& TabPFN~\cite{hollmann2025accurate} & $.205\pm.045/-.588\pm1.162$ & $\mathbf{.152\pm.057/.126\pm.557}$ & $.097\pm.042/.616\pm.308$ & $.149\pm.012/.217\pm.039$ \\
\bottomrule
\end{tabular}
\end{table*}

\begin{table}[t]
\centering
\caption{UL-94 V-0 classification benchmarks over 32 trials. Each entry reports ROC AUC$\uparrow$ as mean $\pm$ sample SD across trials. Lab-only results are grouped by the number $N$ of held-in laboratory formulations, whereas literature-only models use no laboratory data for training and are therefore independent of $N$. Bold marks the best mean within each training domain and laboratory budget.}
\label{tab:ul94-benchmark}
\scriptsize
\setlength{\tabcolsep}{2.4pt}
\begin{tabular}{@{}lcccc@{}}
\toprule
& \multicolumn{3}{c}{Lab} & Literature \\
\cmidrule(lr){2-4}\cmidrule(lr){5-5}
Model & $N=2$ & $N=5$ & $N=10$ & $N$-independent \\
\midrule
Training mean & $.500\pm.000$ & $.500\pm.000$ & $.500\pm.000$ & $.500\pm.000$ \\
Logistic~\cite{cox1958regression} & $.595\pm.130$ & $.700\pm.147$ & $.772\pm.100$ & $.823\pm.033$ \\
Gaussian process~\cite{rasmussen2003gaussian} & $.556\pm.095$ & $.616\pm.114$ & $.668\pm.120$ & $.933\pm.018$ \\
HistGradientBoosting~\cite{friedman2001greedy} & $.500\pm.000$ & $.500\pm.000$ & $.753\pm.092$ & $.892\pm.025$ \\
Random forest & $\mathbf{.606\pm.142}$ & $\mathbf{.747\pm.116}$ & $\mathbf{.795\pm.099}$ & $.807\pm.041$ \\
TabPFN~\cite{hollmann2025accurate} & $.556\pm.106$ & $.685\pm.106$ & $.752\pm.100$ & $\mathbf{.950\pm.017}$ \\
\bottomrule
\end{tabular}
\end{table}

\newcommand{\DS}{\mathcal{D}_{S}}
\newcommand{\DL}{\mathcal{D}_{L}}
\newcommand{\XT}{\mathcal{X}_{T}}
\newcommand{\Normal}{\mathcal{N}}
\newcommand{\IG}{\operatorname{IG}}
\newcommand{\logit}{\operatorname{logit}}
\newcommand{\ind}{\mathbb{I}}

\section{Multi-fidelity Literature-to-Laboratory Calibration}
\label{sec:calibration}

Let
\begin{equation}
\DS=\{(x_j^S,y_j^S)\}_{j=1}^{n_S}
\end{equation}
denote the structured source data extracted from the scientific literature, and let
\begin{equation}
\DL=\{(x_i^L,y_i^L)\}_{i=1}^{n}
\end{equation}
denote the currently observed laboratory data. The source domain is large but heterogeneous and the target laboratory is controlled but contains only a few measured formulations.

This creates a bias--variance tension. A literature-only model is stable because it is trained on many observations, but its numerical predictions may be shifted relative to the target laboratory. A lab-only model is correctly matched to the target protocol, but with only a few observations it can be unstable. We separate the transfer problem into three questions: (1) How strongly should the literature rows enter the nonlinear pooled fit? (2) How should fixed literature and laboratory predictions be shifted, rescaled, and combined? (3) Which of the above two transfer mechanism is more reliable for the currently observed laboratory subset?

The first question is handled by a commensurability-weighted pooling expert, the second by a constrained positive-affine expert, and the third by a Bayesian synthesis layer.

\subsection{ Target Scaling}

For target $t$, let $s_{S,t}:\mathcal{X}\to\mathbb{R}$ be a fixed source-trained predictor. Let
\begin{equation}
\XT=\{x_q\}_{q=1}^{Q}
\end{equation}
be the fixed unlabeled target candidate pool. We define
\begin{equation}
\mu_t=\frac{1}{Q}\sum_{q=1}^{Q}s_{S,t}(x_q),
\qquad
\tau_t^2=\frac{1}{Q-1}\sum_{q=1}^{Q}\{s_{S,t}(x_q)-\mu_t\}^2.
\label{eq:target-scale}
\end{equation}
All target outcomes and expert predictions are expressed on the common scale
\begin{equation}
\widetilde{y}=\frac{y-\mu_t}{\tau_t}.
\label{eq:standardized-response}
\end{equation}
Eq.~\eqref{eq:standardized-response} places the two targets and the two experts on a comparable numerical scale. 
\subsection{Commensurability-Weighted Pooling}

The pooling expert operates at the data level. It continuously
adjusts how strongly the literature records enter a common nonlinear
source--target fit according to their predictive compatibility with
the few-shot observed laboratory subset.

It is motivated by Bayesian dynamic-borrowing methods which adapt the
influence of historical data according to its compatibility with the
current observations
\cite{hobbs2011hierarchical,ibrahim2000power}.
Their central principle is that the amount of historical borrowing
should be determined by empirical source--target agreement.

We operationalize this principle in predictive-residual space by comparing two simple working models
for the literature model's residuals on the observed laboratory
formulations: a source-consistent residual model and a
variance-inflated conflict model. We then use Bayesian model comparison
\cite{kass1995bayes} to obtain the posterior probability that the
observed laboratory residuals are consistent with the source-domain
predictive-error scale. This posterior commensurability probability is then
used as a common discount factor for literature observations.

Let $r_{S,t}$ be a source-only reference predictor. We estimate its ordinary source-domain predictive error by $K$-fold out-of-fold residuals:
\begin{equation}
\widehat{\sigma}_{S,t}
=\left[
\frac{1}{n_S}\sum_{j=1}^{n_S}
\left\{y_j^S-r_{S,t}^{(-\mathrm{fold}(j))}(x_j^S)\right\}^2
\right]^{1/2},
\label{eq:source-scale}
\end{equation}

we use the source-trained predictor and residuals to calculate standardized target residuals. For each currently observed laboratory formulation, we define:
\begin{equation}
z_i^{\mathrm{res}}
=\frac{y_i^L-r_{S,t}(x_i^L)}{\widehat{\sigma}_{S,t}},
\label{eq:target-residual}
\end{equation}
a value near zero indicates that the source reference model behaves on this target formulation approximately as expected. A large absolute value indicates that its target-domain error is several times larger than its ordinary source-domain error. We therefore compare two deliberately simple working models:
\begin{equation}
H_c:z_i^{\mathrm{res}}\sim\Normal(0,1),
\qquad
H_x:z_i^{\mathrm{res}}\sim\Normal(0,\kappa^2),
\qquad \kappa>1.
\label{eq:working-models}
\end{equation}
Here $H_c$ represents a commensurate residual regime: target residuals are on the same scale as normal source-domain prediction errors. The conflict model $H_x$ allows residuals to be wider by a fixed factor $\kappa$. Assuming conditional independence, the evidence favoring the
source-consistent model over the conflict model is summarized by the
log Bayes factor
\begin{equation}
\log\mathrm{BF}_{c,x}(\DL)
=
n\log\kappa
-
\frac{1}{2}(1-\kappa^{-2})
\sum_{i\in\DL}(z_i^{\mathrm{res}})^2.
\label{eq:bayes-factor}
\end{equation}
A complete derivation from the two Gaussian densities is provided in Appendix~\ref{app:bayes-factor}. With equal prior odds on $H_c$ and $H_x$, the posterior commensurability probability is
\begin{equation}
\alpha(\DL)=P(H_c\mid\DL)
=\logit^{-1}\{\log\mathrm{BF}_{c,x}(\DL)\}.
\label{eq:alpha}
\end{equation}
Equivalently, $\alpha=\mathrm{BF}_{c,x}/(1+\mathrm{BF}_{c,x})$. $\alpha(\DL)$ is the posterior probability that the commensurate model stands, we therefore use it as a common sample-weight discount for literature data. Let $\mathcal{F}$ be a regression class supporting nonnegative observation weights, with loss $\ell$. The pooling specialist is
\begin{equation}
\widehat{f}_{P,t}^{\DL}
=\arg\min_{f\in\mathcal{F}}
\left[\alpha(\DL)\sum_{j=1}^{n_S}\ell\{y_j^S,f(x_j^S)\}
+\sum_{i=1}^n\ell\{y_i^L,f(x_i^L)\}
\right].
\label{eq:pooled-fit}
\end{equation}

after fitting the commensurability-weighted pooled model on \(D_L\), its prediction for a new target formulation \(x^*\) is 
\begin{equation}
p^*(\DL)=\frac{\widehat{f}_{P,t}^{\DL}(x^*)-\mu_t}{\tau_t}.
\label{eq:pool-query}
\end{equation}

\subsection{Constrained Positive Affine }

The second expert operates at the prediction level. It assumes that fixed source and few-shot laboratory predictors already summarize much of the formulation information, and it learns only a low-dimensional correction.

It is motivated by the observation that cross-study and
cross-laboratory differences may affect the absolute level and dynamic
range of measured properties more strongly than the underlying
formulation--property trend. For example, LOI values may be shifted
upward or downward across experimental settings, while the range of
pHRR reduction may be compressed or expanded. Nevertheless,
formulations that perform relatively well in the literature may still
tend to perform well in the target laboratory. 

Let \(s_{S,t}\)
denote a fixed source-trained predictor. Its standardized prediction for
laboratory formulation \(i\) is
\begin{equation}
z_{S,i}
=
\frac{s_{S,t}(x_i^L)-\mu_t}{\tau_t},
\label{eq:source-score}
\end{equation}

let
\(
s_{L,t}^{(-i)}:\mathcal{X}\rightarrow\mathbb{R}
\)
denote the laboratory predictor trained on
\(\DL\setminus\{(x_i^L,y_i^L)\}\). Its strict leave-one-out prediction
for formulation \(i\) is
\begin{equation}
z_{L,i}^{(-i)}
=
\frac{s_{L,t}^{(-i)}(x_i^L)-\mu_t}{\tau_t},
\label{eq:lab-score}
\end{equation}

we model
\begin{equation}
\widetilde{y}_i
=\beta_0+bz_{S,i}+c\{z_{L,i}^{(-i)}-z_{S,i}\}+\epsilon_i,
\qquad
\epsilon_i\sim\Normal(0,\sigma_A^2),
\label{eq:affine-model}
\end{equation}
subject to
\begin{equation}
b>0,
\qquad
0\leq c\leq b.
\label{eq:affine-constraints}
\end{equation}
Expanding Eq.~\eqref{eq:affine-model} gives
\begin{equation}
\widetilde{y}_i
=\beta_0+(b-c)z_{S,i}+cz_{L,i}^{(-i)}+\epsilon_i.
\label{eq:affine-expanded}
\end{equation}
Equation~\eqref{eq:affine-expanded} makes the role of each parameter
explicit. The intercept \(\beta_0\) corrects a global source--target
offset. The parameter \(b\) controls the overall scale of the
transferred signal, while \(c\) determines how strongly the prediction
moves from the fixed source score toward the few-shot laboratory score.
The constraints in Eq.~\eqref{eq:affine-constraints} imply
\(b-c\geq 0\) and \(c\geq 0\), so both predictors enter with
nonnegative effective coefficients.

These constraints do not assume that the literature ranking is always
correct. Rather, they encode the more limited few-shot assumption that
the direction of either transferred signal should not be reversed on
the basis of only a small number of laboratory observations. The expert
may correct an offset, compress or expand the prediction range, and
shift its reliance from the source predictor toward the laboratory
predictor, but it cannot exploit either predictor through unstable sign
reversal or negative cancellation.

The constraints alone, however, do not resolve the statistical
instability of estimating three calibration parameters from only a few
laboratory outcomes. We therefore regularize the affine map toward the
identity source transfer. Let
$
\theta=(\beta_0,b,c)^\top.
$
We place the prior
\begin{equation}
\theta\mid\sigma_A^2
\sim
\Normal(m_0,\sigma_A^2K_0^{-1}),
\qquad
\sigma_A^2\sim\IG(2,1),
\label{eq:affine-prior}
\end{equation}
with
\begin{equation}
m_0=(0,1,0)^\top.
\label{eq:affine-prior-mean}
\end{equation}
Here \(K_0=\operatorname{diag}(0.25,4,4)\) is the prior precision matrix up to the factor \(\sigma_A^{-2}\), regularizing the offset, source scale, and laboratory correction.
At this prior center, Eq.~\eqref{eq:affine-model} reduces to
\(\widetilde y_i=z_{S,i}\): no offset is applied, the source scale is
preserved, and the few-shot laboratory predictor receives zero weight.
Thus, when target evidence is weak, the posterior remains close to the
stable source predictor; as laboratory evidence accumulates, it may
depart from this identity map by adjusting the offset, scale, and
source--laboratory balance.

Using the strict leave-one-out score pairs
\(\{(z_{S,i},z_{L,i}^{(-i)})\}_{i=1}^n\), we fit
Eq.~\eqref{eq:affine-model} as a Bayesian linear regression. The
Gaussian likelihood and normal--inverse-gamma prior yield a conjugate
unconstrained posterior for
\(\theta=(\beta_0,b,c)^\top\). We then condition this posterior on the
feasible region
\[
b>0,\qquad 0\le c\le b,
\]
and use the constrained posterior mean
\[
\widehat\theta
=
E[\theta\mid D_L,\ b>0,\ 0\le c\le b]
\]
for prediction. Implementation details are provided in Appendix~\ref{app:affine-inference}.

For prediction at a new target formulation \(x^*\), the laboratory
backbone is refit on all currently observed target data \(D_L\). Let
\[
z_{L,*}^{D_L}
=
\frac{
s_{L,t}^{D_L}(x^*)-\mu_t
}{
\tau_t
}
\]
denote this full-data laboratory score, and let
\[
z_{S,*}
=
\frac{
s_{S,t}(x^*)-\mu_t
}{
\tau_t
}
\]
be the corresponding fixed source score. Using the constrained
posterior mean
$
(\widehat{\beta}_0,\widehat b,\widehat c),
$
the affine expert outputs
\begin{equation}
a^*(D_L)
=
\widehat{\beta}_0
+
\widehat b\,z_{S,*}
+
\widehat c
\left\{
z_{L,*}^{D_L}-z_{S,*}
\right\}.
\label{eq:affine-query}
\end{equation}

\subsection{Bayesian Synthesis of the Two Experts}

The experts address different failure modes. Pooling adapts the amount of source information entering a nonlinear joint fit. Positive-affine transfer adapts location, scale, and relative reliance on fixed source and laboratory prediction scores. Neither mechanism is uniformly preferable, so the final layer learns a convex combination of them from leave-one-out evidence.

For every observed target formulation $i$, let $p_i$ and $a_i$ denote the strict leave-one-out predictions of the pooling and affine specialists. We use the working model
\begin{equation}
\widetilde{y}_i\mid w,\sigma_M^2,p_i,a_i
\sim\Normal\{(1-w)p_i+wa_i,\sigma_M^2\},
\label{eq:synthesis-model}
\end{equation}
with
\begin{equation}
w\sim\operatorname{Uniform}(0,1),
\qquad
\sigma_M^2\sim\IG(2,1).
\label{eq:synthesis-prior}
\end{equation}

\(w=0\) uses only pooling, \(w=1\) uses only affine transfer, and intermediate values interpolate between them. The variance \(\sigma_M^2\) captures the residual disagreement between the observed laboratory outcomes and the convex combination of the two expert predictions.Define
\begin{equation}
r_i=\widetilde{y}_i-p_i,
\qquad
d_i=a_i-p_i,
\qquad
S(w)=\sum_{i=1}^{n}(r_i-wd_i)^2.
\label{eq:synthesis-residuals}
\end{equation}
Here $r_i$ is the residual left by the pooling specialist, while $d_i$ is the direction and magnitude of moving from pooling to affine transfer. If that movement repeatedly corrects the pooling residual, posterior mass shifts toward larger $w$. Integrating out $\sigma_M^2$ gives
\begin{equation}
q(w\mid\DL)
\propto
\left[1+\frac{1}{2}S(w)\right]^{-(2+n/2)}
\ind(0\leq w\leq1).
\label{eq:weight-posterior}
\end{equation}
Rather than selecting the empirically best weight from only two, five, or ten leave-one-out observations, we average over its uncertainty:
\begin{equation}
\overline{w}=E[w\mid\DL]
=\frac{\int_0^1wq(w\mid\DL)\,dw}
{\int_0^1q(w\mid\DL)\,dw}.
\label{eq:posterior-mean-w}
\end{equation}
The final prediction is
\begin{equation}
\widehat{y}^*(\DL)
=\mu_t+\tau_t\left[(1-\overline{w})p^*(\DL)
+\overline{w}a^*(\DL)\right],
\label{eq:final-prediction}
\end{equation}
which is the posterior-mean prediction and therefore the Bayes action.

\subsection{Method Hyperparameters}

It is worth noting that all method hyperparameters described above are fixed before evaluation and shared across
endpoints and laboratory budgets. Each choice follows either a statistical
convention or a model-based rationale. We
give the complete rationale and end-to-end sensitivity study in
Appendix~\ref{app:calibration-sensitivity}. Across the nearby alternatives
examined there, predictive performance merely changes; the proposed method is therefore not supported by a narrowly tuned hyperparameter optimum.

\subsection{Experimental Results}
\label{sec:calibration-results}

Table~\ref{tab:bayesian-transfer} compares Bayesian synthesis with the exact standalone backbones used by its two experts. For LOI, synthesis improves RMSE over the stronger backbone by $.020$ and $.018$ at $N=5$ and $N=10$, respectively, while increasing $R^2$ to $.389$ and $.515$. At $N=2$, literature-only GP remains better by $.006$ RMSE, but synthesis still substantially improves over lab-only RF ($.187$ versus $.247$) and maintains positive mean $R^2$. For pHRR, synthesis performs best at every budget, reducing RMSE over the stronger backbone by $.008$, $.024$, and $.019$ at $N=2,5,10$. At $N=10$, it reaches $.085$ RMSE and $.740$ $R^2$, compared with $.104$ and $.599$ for lab-only RF.

These results show how the two information sources complement one another. Under the smallest budgets, lab-only learning is unstable, producing negative mean $R^2$ at $N=2$, whereas literature models provide stronger initial predictions. As $N$ increases, the controlled measurements increasingly reveal the target laboratory's systematic deviations from literature observations, allowing synthesis to surpass both standalone backbones. The only exception is LOI at $N=2$, where the limited laboratory evidence is insufficient to improve upon the strong literature GP.

The expert ablation in Table~\ref{tab:specialist-ablation} further confirms that the gain does not arise from either calibration strategy alone. Synthesis achieves the best macro RMSE and $R^2$ at all three budgets. Relative to pooling, its RMSE reduction increases from $.003$ at $N=2$ to $.007$ at $N=5$ and $.012$ at $N=10$, while its $R^2$ gain increases from $.034$ to $.072$ and $.095$. The LOO-derived posterior weights increasingly favor pooling for LOI and positive-affine calibration for pHRR as $N$ grows (Table~\ref{tab:posterior-specialist-weights}), demonstrating data-dependent expert selection without manually specified endpoint or budget switches.
\begin{table}[h]
\centering
\caption{Bayesian two-specialist synthesis versus its standalone backbones. The backbones are selected based on the preceding benchmark and used unchanged within Bayesian synthesis. Entries are mean $\pm$ sample SD over 32 trials.}
\label{tab:bayesian-transfer}
\scriptsize
\setlength{\tabcolsep}{2.0pt}
\begin{tabular}{@{}lllccc@{}}
\toprule
Endpoint & Method & Metric & $N=2$ & $N=5$ & $N=10$ \\
\midrule
LOI &lab-only  & RMSE$\downarrow$ & $.247\pm.045$ & $.206\pm.036$ & $.161\pm.028$ \\
& & $R^2\uparrow$ & $-.432\pm.588$ & $.021\pm.326$ & $.378\pm.239$ \\
& literature-only & RMSE$\downarrow$ & $\mathbf{.181\pm.005}$ & $.183\pm.007$ & $.181\pm.011$ \\
& & $R^2\uparrow$ & $\mathbf{.255\pm.035}$ & $.244\pm.060$ & $.236\pm.101$ \\
& Synthesis & RMSE$\downarrow$ & $.187\pm.028$ & $\mathbf{.163\pm.023}$ & $\mathbf{.143\pm.020}$ \\
& & $R^2\uparrow$ & $.188\pm.282$ & $\mathbf{.389\pm.168}$ & $\mathbf{.515\pm.150}$ \\
\midrule
pHRR & lab-only & RMSE$\downarrow$ & $.198\pm.027$ & $.157\pm.040$ & $.104\pm.034$ \\
& & $R^2\uparrow$ & $-.414\pm.572$ & $.125\pm.345$ & $.599\pm.225$ \\
& literature-only & RMSE$\downarrow$ & $.139\pm.006$ & $.139\pm.012$ & $.135\pm.017$ \\
& & $R^2\uparrow$ & $.333\pm.011$ & $.335\pm.020$ & $.347\pm.031$ \\
& Synthesis & RMSE$\downarrow$ & $\mathbf{.131\pm.031}$ & $\mathbf{.115\pm.035}$ & $\mathbf{.085\pm.023}$ \\
& & $R^2\uparrow$ & $\mathbf{.393\pm.224}$ & $\mathbf{.525\pm.227}$ & $\mathbf{.740\pm.105}$ \\
\bottomrule
\end{tabular}
\end{table}

\begin{table}[h]
\centering
\caption{Expert ablation over 32 trials, reported as an equal-weight macro average across LOI and pHRR.}
\label{tab:specialist-ablation}
\scriptsize
\setlength{\tabcolsep}{3.2pt}
\begin{tabular}{@{}lrrrrrr@{}}
\toprule
& \multicolumn{2}{c}{$N=2$} & \multicolumn{2}{c}{$N=5$} & \multicolumn{2}{c}{$N=10$} \\
Method & RMSE & $R^2$ & RMSE & $R^2$ & RMSE & $R^2$ \\
\midrule
Pooling & $.162$ & $.257$ & $.146$ & $.385$ & $.126$ & $.533$ \\
Positive-affine & $.168$ & $.207$ & $.146$ & $.402$ & $.118$ & $.602$ \\
Synthesis & $\mathbf{.159}$ & $\mathbf{.291}$ & $\mathbf{.139}$ & $\mathbf{.457}$ & $\mathbf{.114}$ & $\mathbf{.628}$ \\
\bottomrule
\end{tabular}
\end{table}

\section{Conclusion}

This paper connects formulation-aware literature extraction with target-laboratory prediction. The extraction workflow reconstructs linked formulation records from full papers, while the Bayesian calibration combines commensurability-weighted pooling with positive-affine correction using only leakage-free target evidence. On the controlled EVA benchmark, the synthesis achieves the lowest mean regression error in five of the six endpoint--budget comparisons; the exception is LOI at $N=2$, where the literature Gaussian process is narrowly better. We treat UL-94 separately because monotone regression calibration cannot change ROC AUC.

\section{Limitations and Ethical Considerations}
All articles were manually obtained through open-access channels or institutional subscriptions, without automated crawling or circumvention of access controls. The API services were used under data-protection commitments that submitted content would not be retained or used for model training. We will release the code and derived sample-level facts with source provenance, but not the original articles or MinerU outputs, thereby avoiding redistribution of copyrighted content.

The limitations are as follows. Even the conditions are carefully controlled, the instrument itself still has a relatively large system error of over 10 \% that cannot be eliminated. Formulations containing many blended flame retardants may still exceed the pipeline's ability to recover all component relations reliably. Closely related formulations may still have same representations and features. Furthermore, sometimes components unrelated to flame retardancy are also included, and whether these substances should be incorporated into the downstream prediction model remains to be determined.

\section{Generative AI Usage}
Generative AI was used in two roles. First, a multimodal large language model was a core component of the proposed literature-extraction pipeline and is researched in the paper. Second, general-purpose AI tools assisted with coding, data processing, visualization, and language editing. All AI-assisted outputs were reviewed and validated by the authors, who designed the study, verified the results, interpreted the findings, and take full responsibility for the manuscript.

\bibliographystyle{ACM-Reference-Format}
\bibliography{references}

@article{butler2018machine,
author = {Butler, Keith T. and Davies, Daniel W. and Cartwright, Hugh and Isayev, Olexandr and Walsh, Aron},
title = {Machine learning for molecular and materials science},
journal = {Nature},
year = {2018},
doi = {10.1038/s41586-018-0337-2},
url = {http://dx.doi.org/10.1038/s41586-018-0337-2}
}

@article{ZHAO2026174053,
title = {Intrinsically modified EVA-DC/MH composite cable materials: Triple breakthroughs from tensile strength and long-term aging resistance to fire safety},
journal = {Chemical Engineering Journal},
volume = {531},
pages = {174053},
year = {2026},
issn = {1385-8947},
doi = {https://doi.org/10.1016/j.cej.2026.174053},
url = {https://www.sciencedirect.com/science/article/pii/S1385894726015123},
author = {Neyan Zhao and Pengfei Jia and Yixin Hu and Bin Fei and Bibo Wang}
}

@article{abu2026artificial,
  title={Artificial intelligence integration in materials science},
  author={Abu-Shams, Mohammad},
  journal={Discover Applied Sciences},
  year={2026},
  publisher={Springer}
}

@article{liu2022advanced,
  title={Advanced flame-retardant methods for polymeric materials},
  author={Liu, Bo-Wen and Zhao, Hai-Bo and Wang, Yu-Zhong},
  journal={Advanced Materials},
  volume={34},
  number={46},
  pages={2107905},
  year={2022},
  publisher={Wiley Online Library}
}

@article{li2024asymmetric,
  title={Asymmetric electrolyte design for high-energy lithium-ion batteries with micro-sized alloying anodes},
  author={Li, Ai-Min and Wang, Zeyi and Lee, Taeyong and Zhang, Nan and Li, Tianyu and Zhang, Weiran and Jayawardana, Chamithri and Yeddala, Munaiah and Lucht, Brett L and Wang, Chunsheng},
  journal={Nature Energy},
  volume={9},
  number={12},
  pages={1551--1560},
  year={2024},
  publisher={Nature Publishing Group UK London}
}

@article{zhang2022single,
  title={A single-crystalline native dielectric for two-dimensional semiconductors with an equivalent oxide thickness below 0.5 nm},
  author={Zhang, Yichi and Yu, Jia and Zhu, Ruixue and Wang, Mengdi and Tan, Congwei and Tu, Teng and Zhou, Xuehan and Zhang, Congcong and Yu, Mengshi and Gao, Xiaoyin and others},
  journal={Nature Electronics},
  volume={5},
  number={10},
  pages={643--649},
  year={2022},
  publisher={Nature Publishing Group UK London}
}

@article{audus2017polymer,
  title={Polymer informatics: opportunities and challenges},
  author={Audus, Debra J and de Pablo, Juan J},
  journal={ACS macro letters},
  volume={6},
  number={10},
  pages={1078--1082},
  year={2017},
  publisher={ACS Publications}
}

@article{chen2021polymer,
  title={Polymer informatics: Current status and critical next steps},
  author={Chen, Lihua and Pilania, Ghanshyam and Batra, Rohit and Huan, Tran Doan and Kim, Chiho and Kuenneth, Christopher and Ramprasad, Rampi},
  journal={Materials Science and Engineering: R: Reports},
  volume={144},
  pages={100595},
  year={2021},
  publisher={Elsevier},
  doi={10.1016/j.mser.2020.100595}
}

@article{Tshitoyan2019MaterialsEmbeddings,
  author = {Tshitoyan, Vahe and Dagdelen, John and Weston, Leigh and Dunn, Alexander and Rong, Ziqin and Kononova, Olga and Persson, Kristin A. and Ceder, Gerbrand and Jain, Anubhav},
  title = {Unsupervised Word Embeddings Capture Latent Knowledge from Materials Science Literature},
  journal = {Nature},
  year = {2019},
  volume = {571},
  number = {7763},
  pages = {95--98},
  doi = {10.1038/s41586-019-1335-8},
  url = {https://doi.org/10.1038/s41586-019-1335-8}
}

@article{dagdelen2024structured,
  title={Structured information extraction from scientific text with large language models},
  author={Dagdelen, John and Dunn, Alexander and Lee, Sanghoon and Walker, Nicholas and Rosen, Andrew S and Ceder, Gerbrand and Persson, Kristin A and Jain, Anubhav},
  journal={Nature communications},
  volume={15},
  number={1},
  pages={1418},
  year={2024},
  publisher={Nature Publishing Group UK London}
}

@inproceedings{wang2024docllm,
  title={{DocLLM}: A layout-aware generative language model for multimodal document understanding},
  author={Wang, Dongsheng and Raman, Natraj and Sibue, Mathieu and Ma, Zhiqiang and Babkin, Petr and Kaur, Simerjot and Pei, Yulong and Nourbakhsh, Armineh and Liu, Xiaomo},
  booktitle={Proceedings of the 62nd Annual Meeting of the Association for Computational Linguistics (Volume 1: Long Papers)},
  pages={8529--8548},
  year={2024}
}

@article{huang2026text,
  title={Text mining-assisted machine learning prediction and experimental validation of emission wavelengths},
  author={Huang, Lin and Zhang, Xinyu and Li, Shuxing and Xie, Rongjun},
  journal={npj Computational Materials},
  year={2026},
  publisher={Nature Publishing Group UK London}
}

@article{fan2024openchemie,
  title={{OpenChemIE}: An information extraction toolkit for chemistry literature},
  author={Fan, Vincent and Qian, Yujie and Wang, Alex and Wang, Amber and Coley, Connor W and Barzilay, Regina},
  journal={Journal of Chemical Information and Modeling},
  volume={64},
  number={14},
  pages={5521--5534},
  year={2024},
  publisher={ACS Publications}
}

@article{zhang2022accelerated,
  title={Accelerated design of flame retardant polymeric nanocomposites via machine learning prediction},
  author={Zhang, Zhuoran and Jiao, Zeren and Shen, Ruiqing and Song, Pingan and Wang, Qingsheng},
  journal={ACS Applied Engineering Materials},
  volume={1},
  number={1},
  pages={596--605},
  year={2022},
  publisher={ACS Publications}
}

@article{phan2025machine,
  title={A machine learning platform for polymer flammability prediction},
  author={Phan, Duy Nhat and Morgan, Alexander B and Poudel, Lokendra and Bhowmik, Rahul},
  journal={Polymer Degradation and Stability},
  volume={240},
  pages={111411},
  year={2025},
  publisher={Elsevier}
}

@article{court2021inverse,
  title={Inverse design of materials that exhibit the magnetocaloric effect by text-mining of the scientific literature and generative deep learning},
  author={Court, Callum J and Jain, Apoorv and Cole, Jacqueline M},
  journal={Chemistry of Materials},
  volume={33},
  number={18},
  pages={7217--7231},
  year={2021},
  publisher={ACS Publications}
}

@article{laoutid2009new,
  title={New prospects in flame retardant polymer materials: From fundamentals to nanocomposites},
  author={Laoutid, Fouad and Bonnaud, Leila and Alexandre, Michael and Lopez-Cuesta, J-M and Dubois, Ph},
  journal={Materials science and engineering: R: Reports},
  volume={63},
  number={3},
  pages={100--125},
  year={2009},
  publisher={Elsevier}
}

@article{lazar2020flame,
  title={Flame-retardant surface treatments},
  author={Lazar, Simone T and Kolibaba, Thomas J and Grunlan, Jaime C},
  journal={Nature Reviews Materials},
  volume={5},
  number={4},
  pages={259--275},
  year={2020},
  publisher={Nature Publishing Group UK London}
}

@article{morgan2013overview,
  title={An overview of flame retardancy of polymeric materials: application, technology, and future directions},
  author={Morgan, Alexander B and Gilman, Jeffrey W},
  journal={Fire and materials},
  volume={37},
  number={4},
  pages={259--279},
  year={2013},
  publisher={Wiley Online Library}
}

@article{sut2015interactions,
  title={Interactions in multicomponent flame-retardant polymers: Solid-state NMR identifying the chemistry behind it},
  author={Sut, Aleksandra and Greiser, Sebastian and J{\"a}ger, Christian and Schartel, Bernhard},
  journal={Polymer degradation and stability},
  volume={121},
  pages={116--125},
  year={2015},
  publisher={Elsevier}
}

@article{feng2017fire,
  title={Fire-resistant, strong, and green polymer nanocomposites based on poly (lactic acid) and core--shell nanofibrous flame retardants},
  author={Feng, Jiabin and Sun, Yiqi and Song, Pingan and Lei, Weiwei and Wu, Qiang and Liu, Lina and Yu, Youming and Wang, Hao},
  journal={ACS Sustainable Chemistry \& Engineering},
  volume={5},
  number={9},
  pages={7894--7904},
  year={2017},
  publisher={ACS Publications}
}

@article{mavracic2021chemdataextractor,
  title={ChemDataExtractor 2.0: Autopopulated ontologies for materials science},
  author={Mavracic, Juraj and Court, Callum J and Isazawa, Taketomo and Elliott, Stephen R and Cole, Jacqueline M},
  journal={Journal of Chemical Information and Modeling},
  volume={61},
  number={9},
  pages={4280--4289},
  year={2021},
  publisher={ACS Publications}
}

@article{oztekin2012sources,
  title={Sources of variability in fire test data: a case study on poly (aryl ether ether ketone)(PEEK)},
  author={Oztekin, Ezgi S and Crowley, Sean B and Lyon, Richard E and Stoliarov, Stanislav I and Patel, Parina and Hull, T Richard},
  journal={Combustion and Flame},
  volume={159},
  number={4},
  pages={1720--1731},
  year={2012},
  publisher={Elsevier}
}

@article{schartel2007development,
  title={Development of fire-retarded materials---interpretation of cone calorimeter data},
  author={Schartel, Bernhard and Hull, T Richard},
  journal={Fire and Materials: An International Journal},
  volume={31},
  number={5},
  pages={327--354},
  year={2007},
  publisher={Wiley Online Library},
  doi={10.1002/fam.949}
}

@article{swain2016chemdataextractor,
  title={ChemDataExtractor: a toolkit for automated extraction of chemical information from the scientific literature},
  author={Swain, Matthew C and Cole, Jacqueline M},
  journal={Journal of chemical information and modeling},
  volume={56},
  number={10},
  pages={1894--1904},
  year={2016},
  publisher={ACS Publications}
}

@article{yi2025matablegpt,
  title={MaTableGPT: GPT-Based Table Data Extractor from Materials Science Literature},
  author={Yi, Gyeong Hoon and Choi, Jiwoo and Song, Hyeongyun and Miano, Olivia and Choi, Jaewoong and Bang, Kihoon and Lee, Byungju and Sohn, Seok Su and Buttler, David and Hiszpanski, Anna and others},
  journal={Advanced Science},
  volume={12},
  number={16},
  pages={2408221},
  year={2025},
  publisher={Wiley Online Library}
}

@article{shetty2023general,
  title={A general-purpose material property data extraction pipeline from large polymer corpora using natural language processing},
  author={Shetty, Pranav and Rajan, Arunkumar Chitteth and Kuenneth, Chris and Gupta, Sonakshi and Panchumarti, Lakshmi Prerana and Holm, Lauren and Zhang, Chao and Ramprasad, Rampi},
  journal={npj Computational Materials},
  volume={9},
  number={1},
  pages={52},
  year={2023},
  publisher={Nature Publishing Group UK London},
  doi={10.1038/s41524-023-01003-w}
}

@article{chen2021learning,
  title={Learning properties of ordered and disordered materials from multi-fidelity data},
  author={Chen, Chi and Zuo, Yunxing and Ye, Weike and Li, Xiangguo and Ong, Shyue Ping},
  journal={Nature Computational Science},
  volume={1},
  number={1},
  pages={46--53},
  year={2021},
  publisher={Nature Publishing Group US New York},
  doi={10.1038/s43588-020-00002-x}
}

@inproceedings{cheung2024polyie,
  title={POLYIE: A dataset of information extraction from polymer material scientific literature},
  author={Cheung, Jerry and Zhuang, Yuchen and Li, Yinghao and Shetty, Pranav and Zhao, Wantian and Grampurohit, Sanjeev and Ramprasad, Rampi and Zhang, Chao},
  booktitle={Proceedings of the 2024 Conference of the North American Chapter of the Association for Computational Linguistics: Human Language Technologies (Volume 1: Long Papers)},
  pages={2370--2385},
  year={2024}
}

@article{li2025practical,
  title={Practical machine learning model selection and interpretation for organophosphorus flame retardancy in Epoxy resin},
  author={Li, Jiajun and Zou, Bin and Bekeshev, Amirbek and Akhmetova, Marzhan and Orynbassar, Raigul and Wang, Xin and Hu, Yuan},
  journal={Polymer Degradation and Stability},
  volume={234},
  pages={111209},
  year={2025},
  publisher={Elsevier}
}

@article{chen2023machine,
  title={Machine learning-guided design of organic phosphorus-containing flame retardants to improve the limiting oxygen index of epoxy resins},
  author={Chen, Zhongwei and Yang, Boran and Song, Nannan and Chen, Tingting and Zhang, Qingwu and Li, Changxin and Jiang, Juncheng and Chen, Tao and Yu, Yuan and Liu, Lian X},
  journal={Chemical Engineering Journal},
  volume={455},
  pages={140547},
  year={2023},
  publisher={Elsevier}
}

@inproceedings{gupta2023discomat,
  title={DiSCoMaT: distantly supervised composition extraction from tables in materials science articles},
  author={Gupta, Tanishq and Zaki, Mohd and Khatsuriya, Devanshi and Hira, Kausik and Krishnan, NM Anoop and others},
  booktitle={Proceedings of the 61st Annual Meeting of the Association for Computational Linguistics (Volume 1: Long Papers)},
  pages={13465--13483},
  year={2023}
}

@article{xiao2023flame,
  title={Flame retardant properties of metal hydroxide-based polymer composites: A machine learning approach},
  author={Xiao, Junchen and Hobson, Jose and Ghosh, Arnab and Haranczyk, Maciej and Wang, De-Yi},
  journal={Composites Communications},
  volume={40},
  pages={101593},
  year={2023},
  publisher={Elsevier}
}

@article{wang2024qwen2,
  title={{Qwen2-VL}: Enhancing vision-language model's perception of the world at any resolution},
  author={Wang, Peng and Bai, Shuai and Tan, Sinan and Wang, Shijie and Fan, Zhihao and Bai, Jinze and Chen, Keqin and Liu, Xuejing and Wang, Jialin and Ge, Wenbin and others},
  journal={arXiv preprint arXiv:2409.12191},
  year={2024}
}

@article{liu2023visual,
  title={Visual instruction tuning},
  author={Liu, Haotian and Li, Chunyuan and Wu, Qingyang and Lee, Yong Jae},
  journal={Advances in neural information processing systems},
  volume={36},
  pages={34892--34916},
  year={2023}
}

@article{wang2024mineru,
  title={{MinerU}: An open-source solution for precise document content extraction},
  author={Wang, Bin and Xu, Chao and Zhao, Xiaomeng and Ouyang, Linke and Wu, Fan and Zhao, Zhiyuan and Xu, Rui and Liu, Kaiwen and Qu, Yuan and Shang, Fukai and others},
  journal={arXiv preprint arXiv:2409.18839},
  year={2024}
}

@article{hoerl2000ridge,
  title={Ridge regression: Biased estimation for nonorthogonal problems},
  author={Hoerl, Arthur E and Kennard, Robert W},
  journal={Technometrics},
  volume={42},
  number={1},
  pages={80--86},
  year={2000},
  publisher={Taylor \& Francis}
}

@article{cox1958regression,
  title={The regression analysis of binary sequences},
  author={Cox, David R},
  journal={Journal of the Royal Statistical Society Series B: Statistical Methodology},
  volume={20},
  number={2},
  pages={215--232},
  year={1958},
  publisher={Oxford University Press}
}

@incollection{rasmussen2003gaussian,
  title={Gaussian processes in machine learning},
  author={Rasmussen, Carl Edward},
  booktitle={Summer school on machine learning},
  pages={63--71},
  year={2003},
  publisher={Springer}
}

@article{friedman2001greedy,
  title={Greedy function approximation: a gradient boosting machine},
  author={Friedman, Jerome H},
  journal={Annals of statistics},
  pages={1189--1232},
  year={2001},
  publisher={JSTOR}
}

@article{breiman2001random,
  title={Random forests},
  author={Breiman, Leo},
  journal={Machine learning},
  volume={45},
  number={1},
  pages={5--32},
  year={2001},
  publisher={Springer}
}

@article{hollmann2025accurate,
  title={Accurate predictions on small data with a tabular foundation model},
  author={Hollmann, Noah and M{\"u}ller, Samuel and Purucker, Lennart and Krishnakumar, Arjun and K{\"o}rfer, Max and Hoo, Shi Bin and Schirrmeister, Robin Tibor and Hutter, Frank},
  journal={Nature},
  volume={637},
  number={8045},
  pages={319--326},
  year={2025},
  publisher={Nature Publishing Group UK London}
}

@article{Olivetti2020NLPMaterials,
  author = {Olivetti, Elsa A. and Cole, Jacqueline M. and Kim, Edward and Kononova, Olga and Ceder, Gerbrand and Han, Thomas Yong-Jin and Hiszpanski, Anna M.},
  title = {Data-Driven Materials Research Enabled by Natural Language Processing and Information Extraction},
  journal = {Applied Physics Reviews},
  year = {2020},
  volume = {7},
  number = {4},
  pages = {041317},
  doi = {10.1063/5.0021106},
  url = {https://doi.org/10.1063/5.0021106}
}

@article{hobbs2011hierarchical,
  title   = {Hierarchical Commensurate and Power Prior Models for
             Adaptive Incorporation of Historical Information in
             Clinical Trials},
  author  = {Hobbs, Brian P. and Carlin, Bradley P. and
             Mandrekar, Sumithra J. and Sargent, Daniel J.},
  journal = {Biometrics},
  volume  = {67},
  number  = {3},
  pages   = {1047--1056},
  year    = {2011},
  doi     = {10.1111/j.1541-0420.2011.01564.x}
}

@article{ibrahim2000power,
  title   = {Power Prior Distributions for Regression Models},
  author  = {Ibrahim, Joseph G. and Chen, Ming-Hui},
  journal = {Statistical Science},
  volume  = {15},
  number  = {1},
  pages   = {46--60},
  year    = {2000},
  doi     = {10.1214/ss/1009212673}
}

@article{kass1995bayes,
  title   = {Bayes Factors},
  author  = {Kass, Robert E. and Raftery, Adrian E.},
  journal = {Journal of the American Statistical Association},
  volume  = {90},
  number  = {430},
  pages   = {773--795},
  year    = {1995},
  doi     = {10.1080/01621459.1995.10476572}
}

@article{kennedy2000predicting,
  title   = {Predicting the Output from a Complex Computer Code When Fast Approximations Are Available},
  author  = {Kennedy, Marc C. and O'Hagan, Anthony},
  journal = {Biometrika},
  volume  = {87},
  number  = {1},
  pages   = {1--13},
  year    = {2000},
  doi     = {10.1093/biomet/87.1.1}
}

@article{kennedy2001calibration,
  title   = {Bayesian Calibration of Computer Models},
  author  = {Kennedy, Marc C. and O'Hagan, Anthony},
  journal = {Journal of the Royal Statistical Society: Series B (Statistical Methodology)},
  volume  = {63},
  number  = {3},
  pages   = {425--464},
  year    = {2001},
  doi     = {10.1111/1467-9868.00294}
}

@article{hoeting1999bayesian,
  title   = {Bayesian Model Averaging: A Tutorial},
  author  = {Hoeting, Jennifer A. and Madigan, David and Raftery, Adrian E. and Volinsky, Chris T.},
  journal = {Statistical Science},
  volume  = {14},
  number  = {4},
  pages   = {382--417},
  year    = {1999},
  doi     = {10.1214/ss/1009212519}
}

@article{yao2018stacking,
  title   = {Using Stacking to Average Bayesian Predictive Distributions},
  author  = {Yao, Yuling and Vehtari, Aki and Simpson, Daniel and Gelman, Andrew},
  journal = {Bayesian Analysis},
  volume  = {13},
  number  = {3},
  pages   = {917--1007},
  year    = {2018},
  doi     = {10.1214/17-BA1091}
}

\appendix
\renewcommand{\thefigure}{S\arabic{figure}}
\renewcommand{\thetable}{S\arabic{table}}
\renewcommand{\theHfigure}{appendix.\arabic{figure}}
\renewcommand{\theHtable}{appendix.\arabic{table}}
\setcounter{figure}{0}
\setcounter{table}{0}

\section{Construction of the GT50 Benchmark}
\label{sec:supp_gt50}

\newcommand{\relationlosscaption}{Illustration of relation loss in general materials extraction. Our expert representation enabling downstream models to distinguish formulations with similar nominal compositions but different structural organization.}
\begin{figure}[!ht]
    \centering
    \includegraphics[width=0.90\linewidth]{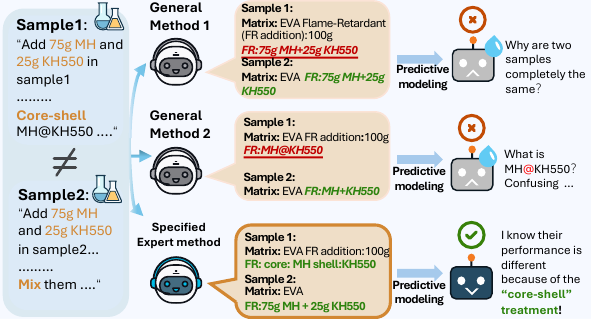}
    \Description{A comparison illustrates how a flat extraction can lose relationships that are represented in the hierarchical formulation records.}
    \caption{\relationlosscaption}
    \label{wrong_retreival}
\end{figure}

GT50 is constructed as a benchmark for hierarchical extraction from flame-retardant ethylene--vinyl acetate (EVA) literature. The initial collection contains 535 included articles. Fifty articles are then selected by purposive stratified sampling.

To reduce omission errors, the structured outputs of the four extraction configurations are pooled into a high-recall candidate set and normalized into a common schema. These records are treated only as annotation proposals. Candidate agreement, prediction frequency, and majority voting are never used as ground-truth evidence.

After candidate adjudication, the researcher performs a source-first completeness pass over formulation tables, performance tables, sample definitions, modified-material descriptions, and relevant result sections to identify records missed by all four extraction configurations. This step ensures that the final benchmark is not restricted to the union of method predictions. Candidate provenance is not treated as annotation evidence, and disagreements among candidate records are resolved against the source rather than by selecting the output of a preferred method.

The formulation-entity table covers 721 unique article--sample keys and contains 2,828 entity rows. The part table contains 1,134 rows from 46 articles, and the performance table contains 721 primary-condition rows. All 50 articles are represented in the performance table, whereas 48 contribute at least one value to the primary performance score after the scope exclusions defined by the evaluation protocol.

\section{Prompt and Workflow Ablations}
\label{sec:prompt_ablation}

We evaluate a $2\times2$ ablation of domain-specific guidance and task decomposition using the same source papers, GPT-5.5 model, target field set, three output views, missing-value convention, and evaluation procedure. The main extraction requests use temperature 0.1, and the supplemental visual stage uses temperature 0. \emph{Direct LLM} performs a single full-paper extraction using minimal schema-level instructions. \emph{Expert Prompt Only} retains the single-pass setting but adds the complete flame-retardant-specific extraction rules. \emph{Task Decomposition Only} separates formulation and performance extraction and passes the reconstructed formulation roster to the performance request, while retaining generic field-level guidance. The \emph{Full Pipeline} combines the staged organization with the domain-specific rules. Outputs from all four configurations are deterministically converted into the same three linked tables and processed using the same evaluation-time normalization.

\begin{sloppypar}
The primary evaluation covers 31 objective fields: five formulation-entity fields, five entity-part fields, and 21 performance and test-condition fields. Sample names, article-internal indices, and entity identifiers are used only for hierarchical alignment and are not scored as extracted facts. Samples are treated as unordered within each paper and are aligned one-to-one using formulation evidence; performance values are never used as alignment anchors.
\end{sloppypar}

We report micro-averaged precision, recall, and F1 over the resulting fact-level true positives, false positives, and false negatives. Explicitly reported loadings and their deterministically equivalent representations are treated as the same underlying fact. Approximate image-derived values and secondary conditioned observations are excluded from the primary score. Confidence intervals are estimated using 10,000 article-cluster bootstrap resamples, thereby preserving dependencies among records extracted from the same paper.

The full pipeline improves overall F1 over Direct LLM, Expert Prompt Only, and Task Decomposition Only by $0.174$, $0.127$, and $0.124$, respectively. The corresponding paired article-cluster 95\% bootstrap intervals are $[0.124,0.226]$,\allowbreak{} $[0.074,0.190]$,\allowbreak{} and $[0.083,0.172]$, all excluding zero. The factorial interaction on the F1 scale is also positive ($0.078$; 95\% bootstrap interval: $[0.005,0.157]$). These results indicate that expert guidance and task decomposition are complementary rather than either component independently explaining the full improvement.

\section{Controlled In-Lab EVA Experimental Set}
\label{sec:inlab_protocol}

We constructed a controlled EVA flame-retardant experimental set to provide measurements obtained under the target laboratory conditions. The set contains 38 formulation records, denoted T01--T38 (37 designed-formulation samples and one contrast sample). The formulation plan was finalized after three days of literature investigation and group discussion.

\noindent\textbf{1. UL-94 test:} UL-94 vertical burning tests were performed using a CZF-3 horizontal and vertical combustion tester according to GB/T 2408-2021. The specimen dimensions were $100 \times 12.7 \times 3$~mm.

\noindent\textbf{2. Limiting oxygen index test:} Limiting oxygen index was measured using an HC-2 oxygen-index instrument according to GB/T 2406.2-2009. The specimen dimensions were $100 \times 6.5 \times 3$~mm.

\noindent\textbf{3. Cone calorimeter test:} Cone calorimetry was conducted using $100 \times 100 \times 3$~mm specimens under an external heat flux of 35~kW/m$^2$. Reported cone-calorimetry values are means over valid replicate runs.

Appendix~\ref{sec:inlab_results} provides the formulation matrix and measurements.

\section{Calibration Derivations and Inference}
\label{app:calibration-derivations}

\subsection{Derivation of the Commensurability Bayes Factor}
\label{app:bayes-factor}

For brevity, write \(z_i=z_i^{\mathrm{res}}\). Under the source-consistent
and variance-inflated conflict models,
\begin{align*}
 p(z_i\mid H_c) &= \frac{1}{\sqrt{2\pi}}\exp\left(-\frac{z_i^2}{2}\right),\\
 p(z_i\mid H_x) &= \frac{1}{\sqrt{2\pi}\kappa}\exp\left(-\frac{z_i^2}{2\kappa^2}\right).
\end{align*}
Assuming conditional independence across the \(n=|\DL|\) observed
laboratory rows,
\begin{align*}
 \mathrm{BF}_{c,x}(\DL)
 &=\prod_{i=1}^{n}\frac{p(z_i\mid H_c)}{p(z_i\mid H_x)}\\
 &=\kappa^n\exp\left[-\frac{1}{2}(1-\kappa^{-2})\sum_{i=1}^{n}z_i^2\right].
\end{align*}

\subsection{Posterior Inference for the Constrained Positive-Affine Expert}
\label{app:affine-inference}

In our implementation, we use a fixed \(65{,}536\)-point scrambled Sobol
design with random seed zero and require at least \(256\) accepted
samples. The same prior, constraints, and numerical procedure are used
for both regression endpoints and all laboratory budgets.

\begin{table}[!ht]
\centering
\caption{Posterior-mean specialist weights across the same 32 splits. Pooling and affine weights sum to one within every split.}
\label{tab:posterior-specialist-weights}
\small
\renewcommand{\arraystretch}{1.1}
\begin{tabular*}{\columnwidth}{@{\extracolsep{\fill}}lrrr@{}}
\toprule
Endpoint and specialist & $N=2$ & $N=5$ & $N=10$ \\
\midrule
LOI pooling weight & .537 & .536 & .581 \\
LOI affine weight & .463 & .464 & .419 \\
pHRR pooling weight & .570 & .466 & .452 \\
pHRR affine weight & .430 & .534 & .548 \\
\bottomrule
\end{tabular*}
\end{table}

\section{Calibration Hyperparameter Sensitivity and Selection Rationale}
\label{app:calibration-sensitivity}

\begin{table*}[!t]
\centering
\caption{Neat-EVA control and ATH-based mineral formulations with key measured properties.}
\label{tab:inlab-formulations-1}
\footnotesize
\setlength{\tabcolsep}{2.3pt}
\begin{tabular*}{\textwidth}{@{\extracolsep{\fill}}lrrrrrrrrrrrr@{}}
\toprule
ID & EVA1828 & g-EVA & ATH & m-ATH & AlHP & AlP & DK-4 MB & Total\,(g) & UL-94 & LOI\,(\%) & pHRR\,(kW/m$^2$) & THR\,(MJ/m$^2$) \\
\midrule
T01 & 200 & -- & -- & -- & -- & -- & -- & 200 & NR & 22 & 920.0 & 87.5 \\
T02 & 80 & -- & 120 & -- & -- & -- & -- & 200 & V-2 & 36.5 & 260.7 & 41.3 \\
T03 & 80 & -- & -- & 120 & -- & -- & -- & 200 & NR & 33 & 178.6 & 43.6 \\
T04 & 140 & -- & -- & 60 & -- & -- & -- & 200 & NR & 24 & 697.1 & 71.8 \\
T05 & 110 & -- & -- & 90 & -- & -- & -- & 200 & NR & 26.5 & 440.9 & 61.5 \\
T06 & 80 & -- & -- & 118 & 2 & -- & -- & 200 & V-0 & 31.5 & 214.7 & 47.3 \\
T07 & 80 & -- & -- & 116 & 4 & -- & -- & 200 & NR & 32 & 169.6 & 42.4 \\
T08 & 80 & -- & -- & 118 & -- & 2 & -- & 200 & NR & 31 & 265.2 & 49.4 \\
T09 & 80 & -- & -- & 116 & -- & 4 & -- & 200 & NR & 32 & 250.8 & 50.2 \\
T10 & 72 & -- & -- & 118 & -- & -- & 10 & 200 & V-0 & 31 & 174.3 & 47.3 \\
T11 & 64 & -- & -- & 116 & -- & -- & 20 & 200 & V-0 & 32.5 & 195.6 & 48.0 \\
\bottomrule
\end{tabular*}
\par\smallskip
\caption{MH-based mineral formulations and key measured properties.}
\label{tab:inlab-formulations-2}
\footnotesize
\setlength{\tabcolsep}{2.3pt}
\begin{tabular*}{\textwidth}{@{\extracolsep{\fill}}lrrrrrrrrrrrrrr@{}}
\toprule
ID & EVA1828 & g-EVA & ATH & m-ATH & MH & m-MH & AlHP & AlP & DK-4 MB & Total\,(g) & UL-94 & LOI\,(\%) & pHRR\,(kW/m$^2$) & THR\,(MJ/m$^2$) \\
\midrule
T12 & 80 & -- & -- & -- & 120 & -- & -- & -- & -- & 200 & NR & 43 & 358.2 & 48.6 \\
T13 & 80 & -- & -- & -- & -- & 120 & -- & -- & -- & 200 & V-0 & 38.5 & 273.4 & 43.7 \\
T14 & 140 & -- & -- & -- & -- & 60 & -- & -- & -- & 200 & NR & 25 & 670.0 & 67.7 \\
T15 & 110 & -- & -- & -- & -- & 90 & -- & -- & -- & 200 & NR & 26 & 552.2 & 63.8 \\
T16 & 80 & -- & -- & -- & -- & 118 & 2 & -- & -- & 200 & V-0 & 38 & 237.5 & 44.4 \\
T17 & 80 & -- & -- & -- & -- & 116 & 4 & -- & -- & 200 & V-0 & 39 & 213.1 & 45.1 \\
T18 & 80 & -- & -- & -- & -- & 118 & -- & 2 & -- & 200 & V-0 & 39 & 249.4 & 49.0 \\
T19 & 80 & -- & -- & -- & -- & 116 & -- & 4 & -- & 200 & V-0 & 38 & 255.4 & 47.4 \\
T20 & 72 & -- & -- & -- & -- & 118 & -- & -- & 10 & 200 & V-0 & 34.5 & 261.1 & 46.7 \\
T21 & 64 & -- & -- & -- & -- & 116 & -- & -- & 20 & 200 & V-0 & 34 & 218.6 & 42.3 \\
\bottomrule
\end{tabular*}
\par\smallskip
\caption{ATH/MH hybrid mineral formulations and key measured properties.}
\label{tab:inlab-formulations-3}
\footnotesize
\setlength{\tabcolsep}{2.3pt}
\begin{tabular*}{\textwidth}{@{\extracolsep{\fill}}lrrrrrrrrrrrrrr@{}}
\toprule
ID & EVA1828 & g-EVA & ATH & m-ATH & MH & m-MH & AlHP & AlP & DK-4 MB & Total\,(g) & UL-94 & LOI\,(\%) & pHRR\,(kW/m$^2$) & THR\,(MJ/m$^2$) \\
\midrule
T22 & 80 & -- & 60 & -- & 60 & -- & -- & -- & -- & 200 & NR & 33 & 288.9 & 41.9 \\
T23 & 80 & -- & -- & 60 & -- & 60 & -- & -- & -- & 200 & NR & 34 & 213.5 & 41.5 \\
T24 & 140 & -- & -- & 30 & -- & 30 & -- & -- & -- & 200 & NR & 27 & 809.5 & 66.2 \\
T25 & 110 & -- & -- & 45 & -- & 45 & -- & -- & -- & 200 & V-2 & 28.5 & 593.5 & 60.7 \\
T26 & 80 & -- & -- & 20 & -- & 100 & -- & -- & -- & 200 & V-0 & 36 & 273.9 & 47.1 \\
T27 & 80 & -- & -- & 100 & -- & 20 & -- & -- & -- & 200 & NR & 34.5 & 234.7 & 43.1 \\
T28 & 80 & -- & -- & 59 & -- & 59 & 2 & -- & -- & 200 & V-0 & 39 & 216.5 & 41.7 \\
T29 & 80 & -- & -- & 59 & -- & 59 & -- & 2 & -- & 200 & NR & 32 & 291.9 & 42.3 \\
T30 & 72 & -- & -- & 59 & -- & 59 & -- & -- & 10 & 200 & V-0 & 39 & 194.5 & 41.4 \\
\bottomrule
\end{tabular*}
\par\smallskip
\caption{Mineral formulations containing compatibilization, crosslinking, or processing additives.}
\label{tab:inlab-formulations-4}
\footnotesize
\setlength{\tabcolsep}{2.3pt}
\begin{tabular*}{\textwidth}{@{\extracolsep{\fill}}lrrrrrrrrrrrrrr@{}}
\toprule
ID & EVA1828 & g-EVA & m-ATH & m-MH & DCP & TAIC & Silicone & AO-1010 & AO-168 & Total\,(g) & UL-94 & LOI\,(\%) & pHRR\,(kW/m$^2$) & THR\,(MJ/m$^2$) \\
\midrule
T31 & 70 & 10 & 120 & -- & -- & -- & -- & -- & -- & 200 & NR & 34.5 & 169.2 & 42.6 \\
T32 & 70 & 10 & -- & 120 & -- & -- & -- & -- & -- & 200 & V-0 & 39.5 & 260.7 & 43.3 \\
T33 & 77 & -- & 120 & -- & 1.2 & 1 & -- & -- & -- & 200 & V-0 & 27 & 204.5 & 41.5 \\
T34 & 77 & -- & -- & 120 & 1.2 & 1 & -- & -- & -- & 200 & V-0 & 33.5 & 300.5 & 44.7 \\
T35 & 77 & -- & 60 & 60 & 1.2 & 1 & -- & -- & -- & 200 & V-0 & 31 & 236.7 & 42.4 \\
T36 & 70 & 10 & 60 & 60 & -- & -- & -- & -- & -- & 200 & V-0 & 36 & 254.8 & 43.4 \\
T37 & 78 & -- & 120 & -- & -- & -- & 1.2 & 0.4 & 0.4 & 200 & V-0 & 31.5 & 172.8 & 42.8 \\
T38 & 78 & -- & -- & 120 & -- & -- & 1.2 & 0.4 & 0.4 & 200 & V-0 & 40 & 234.0 & 43.0 \\
\bottomrule
\end{tabular*}
\end{table*}

We replayed all 192 endpoint--\(N\)--trial splits while changing only the
component under study. A pooling change refits every outer and held-in LOO
weighted learner; an affine-prior change refits every constrained affine
posterior. Each modified pair of LOO specialists then refits the Bayesian
synthesis. The unchanged laboratory and literature backbones are reused.

The method uses one common configuration across both regression endpoints and
all laboratory budgets. We selected \(\kappa=3\) as a moderate conflict scale:
under the alternative model, target residuals may be three times as dispersed
as source out-of-fold residuals, allowing the evidence to reduce source
borrowing without turning shot count into a switch. The affine prior is
centered at identity source calibration, \(m_0=(0,1,0)^\top\). The intercept
precision 0.25 permits target offset correction, whereas the shared slope
precisions of 4 regularize literature scaling and laboratory correction
symmetrically.
The inverse-gamma priors \(\IG(2,1)\) are conjugate defaults
chosen for tractability and to match the unit variance of the standardized
responses. These settings are prespecified cross-endpoint compromises rather
than endpointwise optima.

The \(\kappa\in\{2,3,5\}\) replay is comparatively stable: across the three
budgets, the largest absolute change in macro mean RMSE from \(\kappa=3\) is
about 0.003. The retrospective \(\kappa=5\) row has a slightly better macro
mean at \(N=10\) and a marginally worse one at \(N=2\); replacing the
prespecified value after observing trials 8--39 would turn this robustness
audit into a second tuning stage. Instead, the replay shows that the result is
not supported by a narrow optimum at three.

Changing only the intercept precision from 0.25 to 0.10 or 1.0 changes macro
mean RMSE by at most 0.0020. Slope precision has a small effect on the macro
average: precision 1 is marginally better and precision 16 marginally worse,
most clearly at \(N=10\), where its macro RMSE is about 0.005 above the primary
precision 4. The shared precision 4 is therefore retained as a fixed
intermediate prior; it is not claimed to be endpointwise optimal.

Both variance priors are inconsequential over these ranges. Across the
synthesis-prior settings, macro mean RMSE changes by at most 0.0016 and macro
\(R^2\) by at most 0.013 relative to the primary \(\IG(2,1)\), while the
posterior-mean affine weight shifts by at most 0.015. The affine variance prior
is even less influential, with a macro RMSE change no larger than 0.0003.

\section{Mineral Formulations and Performance Measurements}
\label{sec:inlab_results}

Tables~\ref{tab:inlab-formulations-1}--\ref{tab:inlab-formulations-4} report the 37 EVA formulations used as the target pool in downstream evaluation, together with the neat-EVA control T01. T01 is included because its measurements define the reference values used to calculate the relative LOI and cone-calorimetry targets. \par
Formulation quantities are batch masses in g. Cone-calorimetry values are means over valid replicate runs at 35~kW/m$^2$. Here, g-EVA denotes grafted EVA; m-ATH and m-MH denote modified ATH and MH, respectively; AlHP and AlP denote aluminum hypophosphite and aluminum phosphinate; DK-4 MB denotes the DK-4 masterbatch; and NR denotes no UL-94 rating.

\end{document}